\PassOptionsToPackage{table}{xcolor}
\documentclass[sigconf]{acmart}
\AtBeginDocument{%
  }

\setcopyright{acmlicensed}
\copyrightyear{2018}
\acmYear{2018}
\acmDOI{XXXXXXX.XXXXXXX}
\acmConference[Conference 'XX]{To be set on acceptance}{2027}{Virtual}
\acmISBN{978-1-4503-XX-X/2027/00}

\usepackage{multirow}
\usepackage{booktabs}
\usepackage{subcaption}

\usepackage{amssymb}
\usepackage{array}
\usepackage{xcolor}
\usepackage{colortbl}
\usepackage{makecell}
\usepackage{tabularx} 
\definecolor{cctaccent}{HTML}{5B5147}   
\definecolor{ccthl}{HTML}{ECE6DA}       
\definecolor{cctrow}{HTML}{F4F0E7}      
\definecolor{cctours}{HTML}{E4C07C}     
\definecolor{cctgold}{HTML}{D2A24A}     
\definecolor{cctdash}{HTML}{9A8F7E}     
\definecolor{cctauc}{HTML}{C0392B}   
\definecolor{cctacc}{HTML}{2E5C8A}   
\arrayrulecolor{cctaccent!85}

\begin{document}



\title{CoCoTab: Learning Column Correlations to Fine-Tune Tabular Foundation Models for Insurance Classification}

\author{Binqing Wu}
\authornote{Both authors contributed equally to this research.}
\email{wubinqing.wbq@antgroup.com}
\orcid{0000-0001-8276-0801}
\affiliation{
  \institution{Ant Group}
  \city{Hangzhou}
  \state{Zhejiang}
  \country{China}
}

\author{Wanghui Qiu}
\authornotemark[1]
\email{qiuwanghui.qwh@antgroup.com}
\affiliation{
  \institution{Ant Group}
  \city{Hangzhou}
  \state{Zhejiang}
  \country{China}
}

\author{Xinyi Fu}
\authornote{Corresponding author.}
\email{fxy122992@antgroup.com}
\affiliation{
  \institution{Ant Group}
  \city{Hangzhou}
  \state{Zhejiang}
  \country{China}
}

\author{Tianyi Zheng}
\email{qiongyu.zty@antgroup.com}
\affiliation{
  \institution{Ant Group}
  \city{Hangzhou}
  \state{Zhejiang}
  \country{China}
}

\author{Xiaobo Qin}
\email{kyrie.qxb@antgroup.com}
\affiliation{
  \institution{Ant Group}
  \city{Hangzhou}
  \state{Zhejiang}
  \country{China}
}

\author{Yu Cheng}
\email{cy122623@antgroup.com}
\affiliation{
  \institution{Ant Group}
  \city{Hangzhou}
  \state{Zhejiang}
  \country{China}
}

\author{Ling Chen}
\email{lingchen@cs.zju.edu.cn}
\affiliation{
  \institution{Zhejiang University}
  \city{Hangzhou}
  \state{Zhejiang}
  \country{China}
}

\author{Weiqiang Wang}
\email{weiqiang.wwq@antgroup.com}
\affiliation{
  \institution{Ant Group}
  \city{Hangzhou}
  \state{Zhejiang}
  \country{China}
}

\renewcommand{\shortauthors}{}

\begin{abstract}
Recent tabular foundation models (TFMs) have achieved strong zero-shot performance on public benchmarks for tabular classification. This capability makes them particularly attractive for insurance applications, where many core tasks can be framed as tabular classification problems, but high-quality and task-specific labels are often scarce. Despite this promise, their effectiveness often deteriorates on real-world insurance datasets. One important reason is that insurance tables encode domain-specific correlations among columns that can differ substantially from the synthetic causal structures used to generate the pretraining data. 
To address this limitation, we propose \textbf{CoCoTab}, a fine-tuning framework that captures pairwise and higher-order structural priors from semantic and statistical cues and injects them into pretrained TFMs. CoCoTab introduces (1) an LLM-driven consensus hypergraph to model higher-order semantic correlations through column profiling and consensus grouping; and (2) an adaptive graph to capture dataset-level pairwise correlations through learnable column embeddings. These priors are integrated into TFMs by the hypergraph convolution, auxiliary hypergraph objective, and attention bias, enabling efficient domain adaptation without compromising their general-purpose capabilities. 
Across TALENT, TabArena, and three insurance datasets from Ant Group, CoCoTab outperforms baselines in 73/82 cases.
\end{abstract}





\maketitle

\section{Introduction}
Tabular data lies at the core of high-stakes decision-making in insurance, supporting critical applications such as underwriting, risk assessment, fraud detection, and claims management. Many of these applications can be formulated as tabular classification, where heterogeneous numerical and categorical features from policyholder profiles, policy attributes, and claim histories are used to predict binary or multiclass outcomes. However, insurance tabular classification remains challenging because its decision space often contains irregular regions separated by sharp and feature-specific thresholds. Tree-based models, such as XGBoost \cite{xgboost}, LightGBM \cite{lightgbm}, and CatBoost \cite{catboost}, have thus long dominated this domain, as their recursive and axis-aligned partitioning naturally captures such decision boundaries \cite{grinsztajn2022tree}.

Recent advances in representation learning have enabled Transformers for tabular classification, including FT-Transformer \cite{fttransformer}, TabTransformer \cite{tabtransformer}, and Trompt \cite{trompt}. By learning expressive representations of heterogeneous features, these methods have narrowed the gap with tree-based models and, in some settings, achieved superior performance. Building on this progress and the success of foundation models in language and vision \cite{foundationmodels}, tabular foundation models (TFMs), such as TabPFN \cite{tabpfn,tabpfnv2,tabpfnv3} and TabICL \cite{tabicl,tabiclv2}, have recently emerged. TFMs achieve strong zero-shot performance on public benchmarks without task-specific model design or training \cite{grinsztajn2022tree,tabarena,tabpfnv2,limix2m}, making them particularly attractive for insurance tasks with limited high-quality labels. 

Nevertheless, TFM performance drops substantially when these models are applied directly to insurance data. We attribute this degradation to a mismatch between the column-correlation structures of synthetic pre-training data and insurance tables. Existing TFMs are typically pretrained on synthetic data from structural causal models defined over simple directed acyclic graphs \cite{mitra,bouadi2026shaping}. Insurance data, however, can exhibit feedback. For example, coverage choices affect quoted premiums, which in turn reshape those choices, with these correlations varying by age, health status, and risk level. Such feedback may be underrepresented by acyclic data-generating models. A natural remedy is full-parameter fine-tuning or parameter-efficient fine-tuning (PEFT). Full fine-tuning offers greater adaptation capacity by updating the entire model, whereas PEFT updates only a small subset of parameters and can reduce the risks of overfitting and catastrophic forgetting \cite{tanna2026exploring, KnowsTFM}. However, both typically optimize sample-wise objectives without explicitly modeling domain-specific correlations among columns, potentially limiting their ability to capture the target-domain joint distribution and generalize to rare or unseen feature combinations.

This motivates us to extract structural priors from insurance tables and incorporate them into TFM adaptation, which poses two key challenges. First, \textbf{structural priors are difficult to extract from heterogeneous information}. Insurance tables integrate information from multiple domains, resulting in columns with distinct semantics, distributions, and functional roles. For example, medical insurance data may combine demographics, clinical records, diagnosis codes, treatment histories, and financial claims. Correlations among these heterogeneous columns and column groups can exhibit nonlinear and context-dependent patterns, obscuring the underlying structure. 
Second, \textbf{structural priors are difficult to incorporate without disrupting pretrained representations}. Although TFMs compute pairwise attention between columns within each sample, they do not explicitly encode dataset-level pairwise correlations between columns. Moreover, TFMs rely on implicit layer composition for higher-order column correlations, failing to reliably exploit them from rich semantics in real-world tables. Explicit pairwise and higher-order structural priors could address these limitations, but directly modifying pretrained attention may disrupt learned representations and weaken the model's general-purpose capabilities.

To this end, we propose \textbf{CoCoTab}, to our knowledge the first fine-tuning framework that explicitly incorporates \underline{\textbf{Co}}lumn \underline{\textbf{Co}}rrela-tions when adapting \underline{\textbf{Tab}}ular foundation models to insurance tables. CoCoTab derives priors over pairwise and higher-order column correlations by combining semantic and statistical cues. It incorporates pairwise priors through lightweight attention biases and higher-order priors through hypergraph convolutions and auxiliary supervision, thereby narrowing the structural mismatch between synthetic pretraining data and real-world tables. Our main contributions are as follows:
\begin{itemize}
    \item We introduce an \textbf{LLM-driven consensus hypergraph} to capture higher-order correlations through column profiling and consensus grouping. The profiling prompt integrates each column's textual metadata with its statistical properties, enabling the LLM to leverage world knowledge to identify higher-order correlations among heterogeneous columns. The hypergraph convolution and loss further realize interactions among column groups and encode higher-order correlation structures in the learned representation space.
    \item We introduce a \textbf{lightweight adaptive graph} that derives structural biases from pairwise inner products between learnable column embeddings, adapting cross-column attention in TFMs to dataset-level pairwise correlations without disrupting the pretrained backbone.
    \item CoCoTab outperforms baselines in 73/82 cases across 2 public benchmarks and 3 insurance datasets. 
\end{itemize}

\section{Related Work}
TFMs are mainly pretrained on large-scale synthetic tables to learn transferable representations that can generalize to unseen real-world datasets without per-dataset retraining \cite{tabpfn, tabiclv2}. 
A representative example is TabPFN \cite{tabpfn}, which is pretrained on structural-causal-model priors and approximates Bayesian inference in a single in-context forward pass. Its successors, including TabPFN-v2 \cite{tabpfnv2}, TabPFN-v2.5 \cite{tabpfn25}, and TabPFN-v3 \cite{tabpfnv3}, improve scalability and robustness to heterogeneous datasets. 
TabICL \cite{tabicl} and TabICL v2 \cite{tabiclv2} further enhance efficiency by compressing each row into a small number of tokens for scalable in-context learning. 
Moreover, several works improve specific capabilities of TFMs. For example, LimiX \cite{limix} and LimiX-2M \cite{limix2m} unify multiple tabular tasks under a single interface, including classification, regression, imputation, and data generation. Mitra \cite{mitra} pre-trains on a mixture of synthetic priors that combines structural causal models with tree-based generators.
FEAT \cite{feat} replaces cross-sample self-attention with a linear-complexity dual-axis Mamba architecture, achieving faster inference. Orion-MSP \cite{orionmsp} introduces a multi-scale sparse attention mechanism, reducing the quadratic cost of dense attention. Orion-Bix \cite{orionbix} combines biaxial attention with meta-learned in-context reasoning for few-shot tabular learning. Inpriora \cite{inpriora2026} introduce a dual-path ICL to effectively deal with context and query. TabDPT \cite{ma2025tabdpt} departs from synthetic-only training by combining self-supervised learning with retrieval-based ICL on real data, exhibiting LLM-like power-law scaling. 
Despite rapid progress, most TFM studies focus on architectural design, leaving model adaptation to real-world applications relatively underexplored. 
Some efforts have begun to investigate fine-tuning strategies for TFM adaptation. For example, KnowsTFM \cite{KnowsTFM} injects predefined graph structure to fine-tune small TabPFN- and TabICL-style models for gene microarray tasks. Lexsi Labs \cite{tanna2026exploring} further compares zero-shot inference, meta-learning, supervised fine-tuning, and parameter-efficient fine-tuning across TFMs. However, existing methods still underuse the rich structural priors available in real-world applications.


\section{Preliminaries}

\begin{figure}
    \centering
    \includegraphics[width= \linewidth]{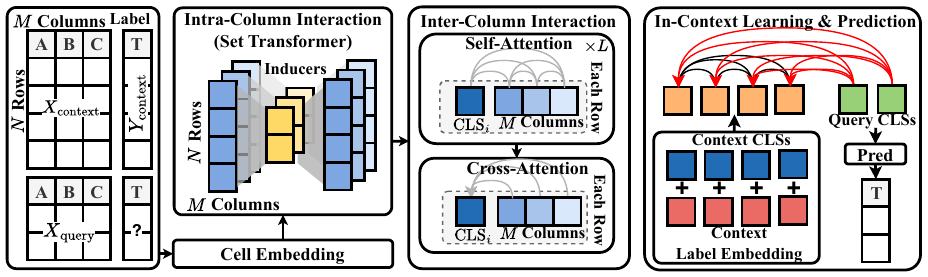}
    \caption{Architecture of a TFM backbone.}
    \label{fig:backbone}
\end{figure}

\subsection{Task Definition of Tabular Classification}
Let $\mathcal{D} = \{(\boldsymbol{X}_i, y_i)\}_{i=1}^{N}$ denote a tabular dataset containing $N$ samples(rows). Each instance $\boldsymbol{X}_i$ is an $M$-dimensional vector combining numerical and categorical attributes. The corresponding label is denoted by $y_i \in \mathcal{Y} = \{0, \dots, C-1\}$, where $C$ is the total number of classes. The objective is to learn a function $f_{\theta}(\boldsymbol{X})$, parameterized by $\theta$, to predict labels.
The optimal parameters $\theta^*$ are learned by minimizing the empirical risk over $\mathcal{D}$:
\begin{equation}
    \theta^* = \arg\min_{\theta} \frac{1}{N} \sum_{i=1}^{N} \mathcal{L}(f_{\theta}(\boldsymbol{X}_i), y_i),
\end{equation}
where $\mathcal{L}$ is the loss function. For multi-class classification where $y_i \in \{0,\dots,C-1\}$, we employ the standard cross-entropy loss:
\begin{equation}
    \mathcal{L}(f_{\theta}(\boldsymbol{X}_i), y_i) = -\log \frac{\exp(f_{\theta}(\boldsymbol{X}_i)[y_i])}{\sum_{c=1}^{C} \exp(f_{\theta}(\boldsymbol{X}_i)[c])},
\label{eq:ce}
\end{equation}
where $f_{\theta}(\boldsymbol{X}_i)[c]$ is the logit for the $c$-th class.

\subsection{Tabular Foundation Model Architecture}
As shown in Fig. \ref{fig:backbone}, given a table with $N$ rows and $M$ columns, a representative TFM consists of the cell embedding, intra-column interaction, inter-column interaction, in-context learning, and prediction module.

\noindent \textbf{Cell Embedding.}
Each cell value is projected into an embedding space:
\begin{equation}
\boldsymbol{H}_{ij}=\mathrm{Embed}(\boldsymbol{X}_{ij}),
\end{equation}
where $\boldsymbol{X}_{ij}$ denotes the cell value at the $i$-th row and $j$-th column, and $\mathrm{Embed}(\cdot)$ is an embedding function. This step transforms heterogeneous column values into unified representations.

\noindent \textbf{Intra-Column Interaction.}
Values within the same column may exhibit distributional patterns that are informative for prediction. 
To model interactions across rows within each column, Set Transformer \cite{settransformer} is typically employed:
\begin{equation}
\boldsymbol{C}_{j}=\mathrm{SetTransformer}(\{\boldsymbol{H}_{ij}\}_{i=1}^{N}),
\end{equation}
where $\boldsymbol{C}_{j} \in \mathbb{R}^{N \times d}$ denotes the representation of column $j$.

\noindent \textbf{Inter-Column Interaction.}
Different columns often provide complementary information and exhibit complex dependencies. TFMs model these dependencies through inter-column interactions performed independently for each row. For row $i$, let $\boldsymbol{R}_i^l \in \mathbb{R}^{M \times d}$ denote the representations of its $M$ columns after the $l$-th attention layer. Self-attention first exchanges information among these columns:
\begin{equation}
\boldsymbol{R}_i^{l+1}
=
\operatorname{Attention}
\left(
\boldsymbol{R}_i^l,
\boldsymbol{R}_i^l,
\boldsymbol{R}_i^l
\right), l=0,\ldots,L-1,
\end{equation}
where $\boldsymbol{R}_i^0 = \{\boldsymbol{C}_{ij}\}_{j=1}^{M}$. Cross-attention then uses $m$ learnable \texttt{[CLS]} tokens
$\boldsymbol{CLS}_i\in\mathbb{R}^{m\times d}$ as queries to aggregate the representations:
\begin{equation}
\boldsymbol{U}_i
=
\operatorname{Attention}
\left(
\boldsymbol{CLS}_i,
\boldsymbol{R}_i^L,
\boldsymbol{R}_i^L
\right),
\end{equation}
where $\boldsymbol{U}_i \in\mathbb{R}^{m\times d}$ denotes the compressed representation of row $i$.

\noindent \textbf{In-Context Learning and Prediction.}
After intra-column and inter-column interactions, TFMs make predictions via in-context learning. Given a labeled context set $\boldsymbol{U}_{\mathrm{c}}=\{\boldsymbol{U}_i\}_{i=1}^{N_{\mathrm{c}}}$ and an unlabeled query set $\boldsymbol{U}_{\mathrm{q}}=\{\boldsymbol{U}_i\}_{i=1}^{N_{\mathrm{q}}}$, where $N_{\mathrm{c}}$ and $N_{\mathrm{q}}$ denote the numbers of context and query samples, respectively, the model first incorporates the context labels into the context row representations:
\begin{equation}
\widetilde{\boldsymbol{U}}_{\mathrm{c}} = \boldsymbol{U}_{\mathrm{c}} + \operatorname{Embed}(\boldsymbol{y}_{\mathrm{c}}).
\end{equation}
The query representations then attend to the label-conditioned context representations:
\begin{equation}
\boldsymbol{H}_{\mathrm{q}}
=
\operatorname{Attention}
\left(
\boldsymbol{U}_{\mathrm{q}},
\widetilde{\boldsymbol{U}}_{\mathrm{c}},
\widetilde{\boldsymbol{U}}_{\mathrm{c}}
\right),
\end{equation}
where this attention pattern allows each query sample to retrieve task-relevant information from the labeled context set while preventing information leakage from the query labels. The final prediction is obtained by an output projection:
\begin{equation}
\hat{\boldsymbol{y}}_{\mathrm{q}} = g(\boldsymbol{H}_{\mathrm{q}}),
\end{equation}
where $g(\cdot)$ is typically an MLP. Through large-scale pretraining, TFMs learn transferable priors over diverse tabular distributions and perform zero-shot prediction on unseen datasets.

\section{Methodology}
\subsection{Overview}

\begin{figure}
    \centering
    \includegraphics[width=0.8 \linewidth]{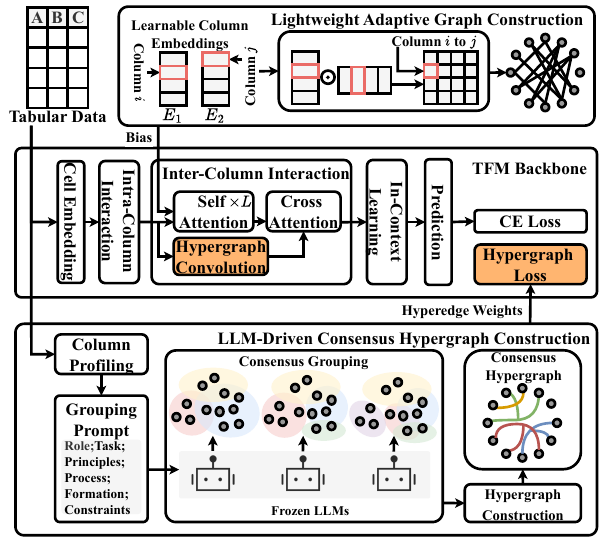}
    \caption{Framework of CoCoTab.}
    \label{fig:framework}
\end{figure}

Fig.~\ref{fig:framework} illustrates the CoCoTab framework. Given an input table, the TFM backbone first models intra-column interactions to obtain initial column representations. CoCoTab then captures inter-column correlations at two complementary levels. For pairwise correlations, an \textbf{adaptive graph} derives a structural bias from learnable column embeddings to guide inter-column attention without disrupting the pretrained backbone. For higher-order correlations, an LLM-driven \textbf{consensus hypergraph} identifies stable semantic column groups via column profiling and consensus grouping. The \textbf{hypergraph convolution} interacts group-level information among hyperedges. The \textbf{hypergraph loss} pulls representations within the same hyperedge closer while separating those across different hyperedges. Finally, an output module predicts labels from the representations refined through in-context learning.

\subsection{Lightweight Adaptive Graph Construction for Pairwise Correlations}
To capture task-specific pairwise correlations without updating the whole pretrained backbone, we introduce a lightweight adaptive graph that serves as a structural bias for inter-column attention. 
Inspired by recent graph learning strategies \cite{wu2025millgnn,wu2026airdde,wu2023weathergnn,wu2026spadets}, we parameterize the graph using two low-dimensional column embeddings $\boldsymbol{E}_1\in\mathbb{R}^{M\times d_m}$ and $\boldsymbol{E}_2\in\mathbb{R}^{M\times d_m}$, whose rows encode task-specific properties of the $M$ columns in their query and key roles, respectively. The embeddings are learned jointly during training and fixed at inference, providing a dataset-level structural prior shared across samples. The adjacency matrix is formulated as:
\begin{equation}
\boldsymbol{B}=\operatorname{softmax}\!\left(\operatorname{ReLU}\!\left(\boldsymbol{E}_1\boldsymbol{E}_2^\top\right)\right),
\end{equation}
where $\boldsymbol{B}\in\mathbb{R}^{M\times M}$ is the dataset-level graph. Each entry $\boldsymbol{B}_{ij}$ measures how strongly column $i$ should attend to column $j$. $\boldsymbol{B}$ is then incorporated into each self-attention layer during inter-column interaction. It is added to the scaled dot-product attention logits before the softmax:
\begin{equation}
\boldsymbol{R}^{l+1}=\operatorname{softmax}(\boldsymbol{Q}^l(\boldsymbol{K}^l)^{\top}/\sqrt{d}+\boldsymbol{B})\boldsymbol{V}^l,
\end{equation}
where $\boldsymbol{R}^{0}$ denotes the column representations obtained after intra-column interaction (Eq.4). $\boldsymbol{R}^{l}$ denotes the representations after $l$ self-attention layers. $\boldsymbol{Q}^l,\boldsymbol{K}^l,\boldsymbol{V}^l$ are the query, key, and value projections of $\boldsymbol{R}^{l}$, respectively. $\boldsymbol{B}$ is shared across all self-attention layers, providing a consistent structural prior that complements content-based attention and adaptively reweights interactions between column pairs.


\subsection{LLM-Driven Consensus Hypergraph Construction for Higher-Order Correlations}
\noindent\textbf{Column Profiling.}
Given a table, this module constructs a metadata descriptor for each column from semantic and statistical perspectives. The semantic metadata includes the column name, data type, nullability, and sampled values, capturing the business meaning and functional role of the column. The statistical metadata includes the null rate, unique count, unique rate, and distributional statistics (i.e., $\min$, $\max$, mean, and std), characterizing the data distribution, sparsity, and cardinality profile. The resulting descriptors are serialized as a JSON payload and inserted into the grouping prompt template.

\begin{figure}
    \centering
    \includegraphics[width= 0.75 \linewidth]{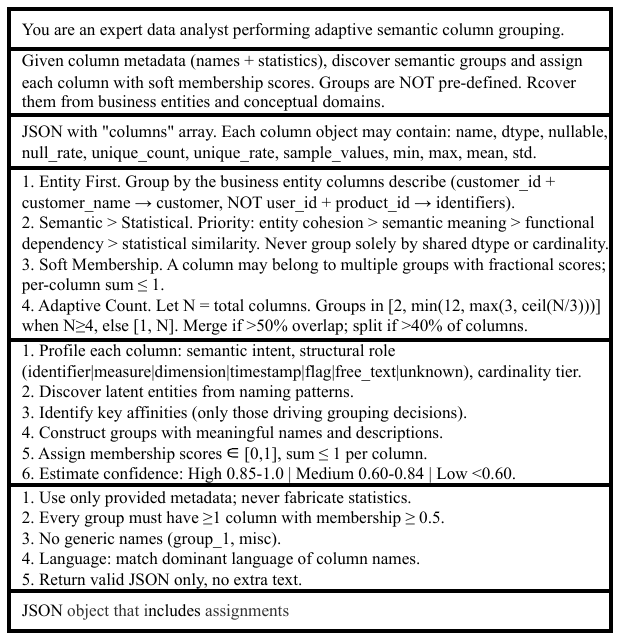}
    \caption{Grouping prompt template.}
    \label{fig:prompt}
\end{figure}

\noindent\textbf{Grouping Prompt Template.}
Figure \ref{fig:prompt} presents the grouping prompt template based on four principles, which favors semantic coherence over superficial similarity. 
(1) \textit{entity-first} guides the model to organize columns by real-world entities, keeping fields that describe the same concept together.
(2) \textit{semantic priority} enforces an ordering from entity cohesion and meaning to functional dependency and statistics, avoiding grouping by type or distribution alone.
(3) \textit{soft membership} allows ambiguous or relational columns to contribute fractionally to multiple semantic groups.
(4) \textit{adaptive cardinality} allows the LLM to infer the number of groups from the complexity of the table while merging redundant groups and splitting overly broad ones.

\noindent\textbf{Consensus Grouping.}
Due to the stochastic nature of LLM generation, a single grouping may be noisy or unstable. We invoke the grouping prompt $K$ times for the LLM, with each run producing a group assignment matrix $\boldsymbol{S}^{k}$. Since group names and counts may vary across runs, direct label alignment is infeasible. Instead, we convert each assignment into a co-grouping matrix $\boldsymbol{G}^{k} = \boldsymbol{S}^{k} (\boldsymbol{S}^{k})^\top \in\mathbb{R}^{M\times M}$, where $\boldsymbol{G}^{k}_{ij}$ quantifies the confidence that columns $i$ and $j$ belong to the same semantic group in run $k$. The consensus matrix is then computed by averaging co-grouping matrices over all runs:
\begin{equation}
    \boldsymbol{G} = \frac{1}{K}\sum_{k=1}^{K}\boldsymbol{G}^{k},
\end{equation}
where $\boldsymbol{G}\in[0,1]^{M\times M}$. $\boldsymbol{G}_{ij}=1$ means that columns $i$ and $j$ are always grouped together, whereas $\boldsymbol{G}_{ij}=0$ means that they are never grouped.

We then apply agglomerative hierarchical clustering using average linkage. The dendrogram is cut to obtain $G$ clusters, where $G$ is chosen as the most frequent number of groups observed across the $K$ runs. The resulting clusters constitute the final consensus grouping, denoted by $\{\mathcal{G}_1,\ldots,\mathcal{G}_{G}\}$.

\noindent\textbf{Hypergraph Construction.}
We encode the consensus grouping as a weighted hypergraph
$\mathcal{H}=(\mathcal{V},\mathcal{E},\mathcal{A},\boldsymbol{\omega})$,
where each vertex corresponds to a column, i.e.,
$\mathcal{V}=\{\boldsymbol{v}_{1},\ldots,\boldsymbol{v}_{M}\}$ with $\boldsymbol{v}_{j}$ representing a column.
Each hyperedge corresponds to a consensus group, i.e.,
$\mathcal{E}=\{\mathcal{G}_g\}_{g=1}^{G}$.
The incidence matrix of the hypergraph $\mathcal{A}\in\{0,1\}^{M\times G}$ denotes the column-group membership, where $\mathcal{A}_{jg}=1$ indicates that column $j$ belongs to hyperedge $g$. 

\begin{figure}[t]
    \centering
    \includegraphics[width= 0.8 \linewidth]{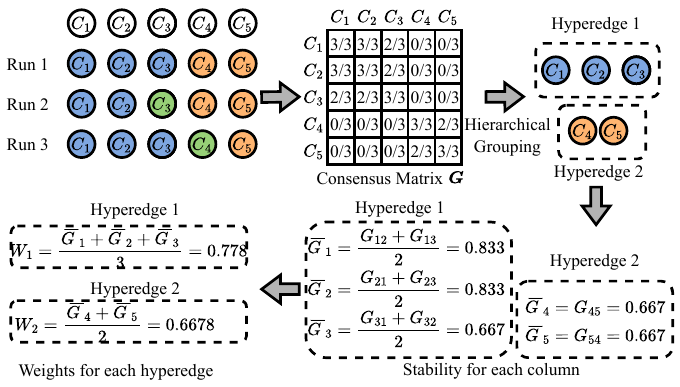}
    \caption{Hypergraph construction. Each circle denotes a column, and its color indicates the assignment.}
    \label{fig:hypergraph_example}
\end{figure}

The hyperedge weights are derived from the consensus matrix $\boldsymbol{G}$ (Eq.12) to reflect the reliability of each semantic group. 
For column $j$, we quantify its group stability by aggregating its consensus scores with other columns assigned to consensus group $\mathcal{G}_g$ and then averaging the stability of the columns in each hyperedge:
\begin{equation}
\omega_g =
\frac{1}{|\mathcal{G}_g|(|\mathcal{G}_g|-1)}
\sum_{\boldsymbol{v}_j \in \mathcal{G}_g}
\sum_{\boldsymbol{v}_\ell \in
\mathcal{G}_g \setminus \{\boldsymbol{v}_j\}}
\boldsymbol{G}_{j\ell},
\end{equation}
Here, the inner term measures the stability of each column assignment, while the outer average quantifies the overall stability and coherence of the consensus group. A larger $\omega_g$ indicates a more reliable hyperedge.
The hyperedge weights are defined as $\boldsymbol{\omega}=\{\omega_g\}_{g=1}^{G}$. For clarity, Fig.~\ref{fig:hypergraph_example} illustrates the construction process of a hypergraph.

\subsection{Hypergraph Convolution and Structural Regularization}

We use the consensus hypergraph to propagate information among groups of correlated columns. Unlike existing hypergraph work \cite{ada,sthyper}, which focuses solely on convolution, we further align the learned column representations with the consensus structure through a structure-aware regularization loss. 
Given the hypergraph incidence matrix $\mathcal{A}\in\{0,1\}^{M\times G}$ and hypergraph weights $\boldsymbol{\omega}$, we conduct three-stage hypergraph convolution. 
First, column representations are aggregated within each hyperedge:
\begin{equation}
\widetilde{\boldsymbol{H}}_g
=
\frac{\omega_g}{|\mathcal{G}_g|}
\sum_{j=1}^{M}
\mathcal{A}_{jg}\boldsymbol{C}_j\boldsymbol{\Theta}_1,
\end{equation}
where $\boldsymbol{C}_j$ is the column representation from intra-column interaction (Eq.4). Second, information is exchanged across hyperedges using attention:
\begin{equation}
\beta_{gg'}
=
\frac{
\exp\left(
\widetilde{\boldsymbol{H}}_g^\top
\widetilde{\boldsymbol{H}}_{g'}/\sqrt{d}
\right)
}{
\sum_{k=1}^{G}
\exp\left(
\widetilde{\boldsymbol{H}}_g^\top
\widetilde{\boldsymbol{H}}_k/\sqrt{d}
\right)
},
\qquad
\widehat{\boldsymbol{H}}_g
=
\sum_{g'=1}^{G}
\beta_{gg'}
\widetilde{\boldsymbol{H}}_{g'}
\boldsymbol{\Theta}_2.
\end{equation}
Finally, the updated hyperedge representations are propagated back to
their incident columns:
\begin{equation}
\boldsymbol{C}'_j
=
\boldsymbol{C}_j
+
\sigma\left(
\sum_{g=1}^{G}
\mathcal{A}_{jg}\omega_g\widehat{\boldsymbol{H}}_g
\right)
\boldsymbol{\Theta}_3,
\end{equation}
where $\boldsymbol{\Theta}_1$, $\boldsymbol{\Theta}_2$, and
$\boldsymbol{\Theta}_3$ are learnable parameters. Thus,
$\boldsymbol{C}'_j$ incorporates cross-group higher-order correlations. 

We then combine the hypergraph-enhanced representation with the output of self-attention in the inter-column interaction (Eq.5): $\bar{\boldsymbol{R}}_j=\boldsymbol{C}'_j+\boldsymbol{R}^{L}_j$.
The representation-induced affinity is then defined as
\begin{equation}
\boldsymbol{P}_{j\ell}
=
\frac{
\exp\left(
\operatorname{sim}
(\bar{\boldsymbol{R}}_j,\bar{\boldsymbol{R}}_\ell)/\tau
\right)
}{
\sum_{m=1}^{M}
\exp\left(
\operatorname{sim}
(\bar{\boldsymbol{R}}_j,\bar{\boldsymbol{R}}_m)/\tau
\right)
},
\end{equation}
where $\operatorname{sim}(\cdot,\cdot)$ is cosine similarity. $\tau$ is a temperature parameter.

Let $\bar{\boldsymbol{G}}$ denote the row-normalized consensus matrix $\boldsymbol{G}$ (Eq.12), which encodes the structural affinity between columns induced by the consensus hypergraph. 
We align the learned affinity $\boldsymbol{P}$ with the structural
affinity $\bar{\boldsymbol{G}}$ using
\begin{equation}
\mathcal{L}_{\mathrm{struct}}
=
-\sum_{j=1}^{M}
\alpha_j
\sum_{\ell=1}^{M}
Q_{j\ell}\log P_{j\ell},
\end{equation}
where $\alpha_j = \Sigma_{g=1}^{G} \mathcal{A}_{jg}\omega_g$. Consequently, reliable consensus groups exert stronger structural constraints, while uncertain groups have less influence on the learned
representation space.

\begin{table}[t]
\centering
\caption{Statistics of TALENT, TabArena, and Medical insurance tables. Bin and Multi for binary and multiple classification, respectively.}
\label{tab:benchmark_statistics}
\resizebox{0.8 \linewidth}{!}{
\begin{tabular}{lcccc}
\toprule
\rowcolor{ccthl} & \#Datasets & \#Rows & \#Feat & Pos. Ratio \\
\midrule
TALENT-Bin & 120 & 768-129880 & 3-308 & 0.0085-0.5000 \\
TALENT-Multi & 80 & 841-671205 & 3-256 & - \\
TabArena-Bin & 30 & 748-150000 & 4-1776 & 0.0178-0.5000 \\
TabArena-Multi & 8 & 898-78053 & 6-1617 & - \\
\midrule
Long-Term & 1 & 3{,}370{,}702 & 632 & 0.0211 \\
Short-term & 1 & 827{,}613 & 634 & 0.0376 \\
Pet & 1 & 3{,}819{,}022 & 417 & 0.1938 \\
\bottomrule
\end{tabular}}
\end{table}

\begin{figure}[t]
\centering
\includegraphics[width=0.98\linewidth]
  {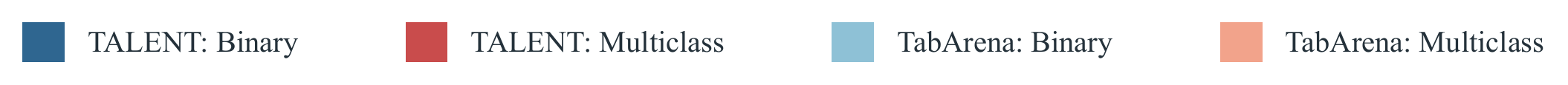}
\par\medskip

\subcaptionbox{Feature-count distribution%
  \label{fig:open_stats_feat}}[0.48\linewidth]{%
  \includegraphics[width=\linewidth]
    {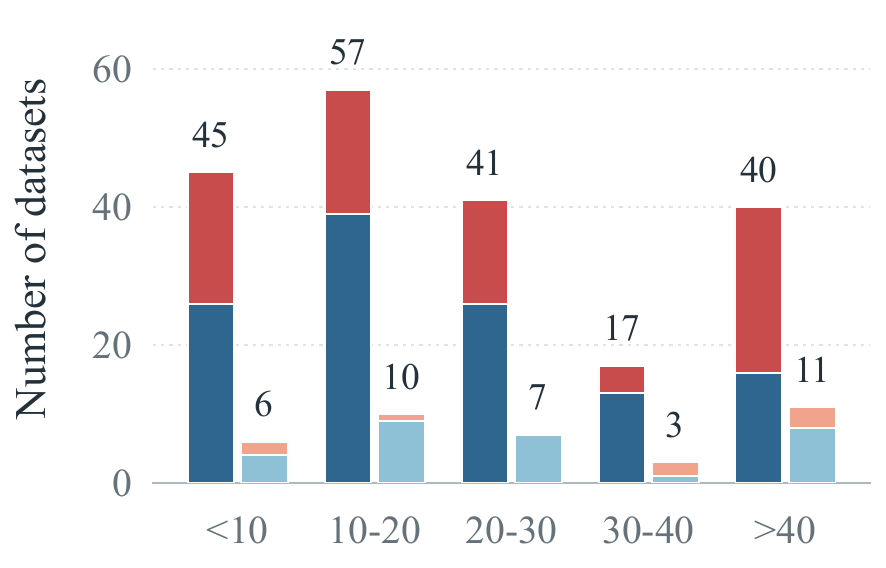}%
}
\hfill
\subcaptionbox{Row-count distribution%
  \label{fig:open_stats_row}}[0.48\linewidth]{%
  \includegraphics[width=\linewidth]
    {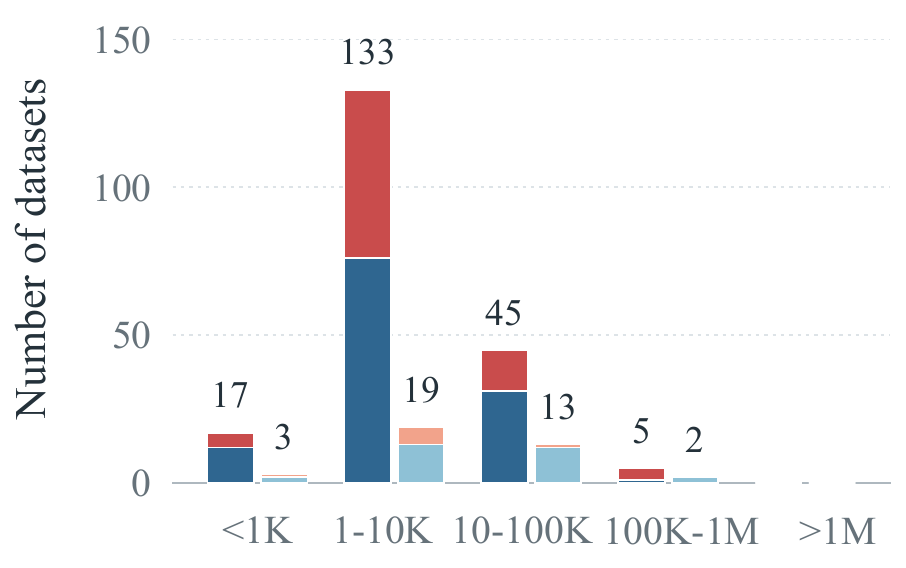}%
}
\caption{Distributions of \# features and rows about TALENT and TabArena. Empty bars indicate an empty bin.}
\label{fig:open_stats}
\end{figure}

\begin{table*}[t]
\centering
\caption{Binary-classification results.}
\label{tab:res_binary}
\footnotesize\setlength{\tabcolsep}{2pt}
\begin{tabular}{ll|cccccccc|cccccccc}
\toprule
\multicolumn{2}{c|}{Backbone} & \multicolumn{8}{c|}{TabICL v2} & \multicolumn{8}{c}{TabPFN v3}\\
\midrule
\rowcolor{ccthl}
\multicolumn{2}{c|}{Method}
& \multicolumn{2}{c}{Zero-Shot} & \multicolumn{2}{c}{Full FT} & \multicolumn{2}{c}{PEFT} & \multicolumn{2}{c|}{CoCoTab}
& \multicolumn{2}{c}{Zero-Shot} & \multicolumn{2}{c}{Full FT} & \multicolumn{2}{c}{PEFT} & \multicolumn{2}{c}{CoCoTab}\\
\midrule
Dataset & Metric & AUC & ACC & AUC & ACC & AUC & ACC & AUC & ACC & AUC & ACC & AUC & ACC & AUC & ACC & AUC & ACC\\
\midrule
\multirow{4}{*}{\shortstack{TALENT}}
 & {<}1K & 0.8830 & 0.8402 & \textbf{\textcolor{cctauc}{0.8839}} & \textbf{\textcolor{cctauc}{0.8427}} & 0.7319 & 0.6705 & 0.8830 & 0.8402 & 0.8828 & \textbf{\textcolor{cctauc}{0.8405}} & \textbf{\textcolor{cctauc}{0.8834}} & 0.8388 & 0.8827 & 0.8395 & 0.8814 & 0.8401 \\
 & 1K--10K & 0.8886 & 0.8704 & 0.8420 & 0.7955 & 0.7686 & 0.7160 & \textbf{\textcolor{cctauc}{0.8890}} & \textbf{\textcolor{cctauc}{0.8706}} & 0.8886 & 0.8709 & 0.8889 & 0.8709 & 0.8871 & 0.8694 & \textbf{\textcolor{cctauc}{0.8920}} & \textbf{\textcolor{cctauc}{0.8754}} \\
 & 10K--100K & 0.8667 & 0.8327 & 0.8028 & 0.7686 & 0.7462 & 0.7393 & \textbf{\textcolor{cctauc}{0.8726}} & \textbf{\textcolor{cctauc}{0.8500}} & 0.8670 & 0.8291 & 0.8671 & 0.8290 & 0.8708 & 0.8358 & \textbf{\textcolor{cctauc}{0.8718}} & \textbf{\textcolor{cctauc}{0.8362}} \\
 & 100K--1000K & 0.9930 & 0.9535 & 0.9923 & 0.9514 & 0.9770 & 0.7855 & \textbf{\textcolor{cctauc}{0.9957}} & \textbf{\textcolor{cctauc}{0.9642}} & 0.9935 & 0.9538 & 0.9934 & 0.9541 & 0.9938 & \textbf{\textcolor{cctauc}{0.9560}} & \textbf{\textcolor{cctauc}{0.9939}} & 0.9557 \\
 & Overall & 0.8833 & 0.8586 & 0.8370 & 0.7942 & 0.7612 & 0.7184 & \textbf{\textcolor{cctauc}{0.8855}} & \textbf{\textcolor{cctauc}{0.8633}} & 0.8834 & 0.8580 & 0.8836 & 0.8578 & 0.8834 & 0.8587 & \textbf{\textcolor{cctauc}{0.8867}} & \textbf{\textcolor{cctauc}{0.8627}} \\
\midrule
\multirow{4}{*}{TabArena} & {<}1K & \textbf{\textcolor{cctauc}{0.7843}} & 0.7664 & 0.7808 & 0.7696 & 0.7815 & \textbf{\textcolor{cctauc}{0.7729}} & \textbf{\textcolor{cctauc}{0.7843}} & 0.7664 & 0.7837 & 0.7663 & 0.7780 & 0.7564 & 0.7838 & 0.7630 & \textbf{\textcolor{cctauc}{0.7852}} & \textbf{\textcolor{cctauc}{0.7696}} \\
 & 1K--10K & 0.8746 & 0.9095 & 0.8743 & 0.9105 & 0.8254 & 0.8218 & \textbf{\textcolor{cctauc}{0.8788}} & \textbf{\textcolor{cctauc}{0.9130}} & 0.8774 & 0.9102 & 0.8773 & 0.9111 & 0.8739 & 0.9086 & \textbf{\textcolor{cctauc}{0.8780}} & \textbf{\textcolor{cctauc}{0.9118}} \\
 & 10K--100K & 0.7941 & 0.7920 & 0.8050 & 0.8011 & 0.8021 & 0.7969 & \textbf{\textcolor{cctauc}{0.8086}} & \textbf{\textcolor{cctauc}{0.8332}} & 0.8003 & 0.7899 & 0.8003 & 0.7902 & 0.8015 & 0.7964 & \textbf{\textcolor{cctauc}{0.8035}} & \textbf{\textcolor{cctauc}{0.7973}} \\
 & 100K--1000K & 0.9278 & 0.9024 & 0.9296 & 0.9504 & 0.9238 & 0.9010 & \textbf{\textcolor{cctauc}{0.9299}} & \textbf{\textcolor{cctauc}{0.9515}} & 0.9272 & 0.8708 & 0.9272 & 0.8712 & 0.9272 & 0.8694 & \textbf{\textcolor{cctauc}{0.9275}} & \textbf{\textcolor{cctauc}{0.8721}} \\
 & Overall & 0.8410 & 0.8505 & 0.8443 & 0.8592 & 0.8216 & 0.8149 & \textbf{\textcolor{cctauc}{0.8479}} & \textbf{\textcolor{cctauc}{0.8707}} & 0.8442 & 0.8470 & 0.8434 & 0.8462 & 0.8431 & 0.8479 & \textbf{\textcolor{cctauc}{0.8457}} & \textbf{\textcolor{cctauc}{0.8507}} \\
\midrule
\multirow{3}{*}{Insurance} & Long-Term & 0.5758 & 0.6965 & 0.5951 & 0.6968 & 0.5397 & 0.5015 & \textbf{\textcolor{cctauc}{0.5967}} & \textbf{\textcolor{cctauc}{0.7046}} & -- & -- & -- & -- & -- & -- & -- & -- \\
& Short-Term & 0.5768 & 0.8386 & 0.5994 & 0.6117 & 0.5449 & \textbf{\textcolor{cctauc}{0.9601}} & \textbf{\textcolor{cctauc}{0.6021}} & 0.5864 & -- & -- & -- & -- & -- & -- & -- & -- \\
& Pet & 0.5747 & 0.5363 & 0.6192 & 0.5076 & 0.5610 & \textbf{\textcolor{cctauc}{0.5479}} & \textbf{\textcolor{cctauc}{0.6239}} & 0.5150 & -- & -- & -- & -- & -- & -- & -- & -- \\
\bottomrule
\end{tabular}

\end{table*}

The final training loss is formulated as:
\begin{equation}
\mathcal{L}
=\mathcal{L}_{\text{clf}}+\lambda \mathcal{L}_{\text{struct}},
\label{eq:totalobj}
\end{equation}
where $\lambda$ controls the contribution of the hypergraph-guided structure loss. $\mathcal{L}_{\text{clf}}$ is the CE loss for classification.

\begin{table*}[t]
\centering
\caption{Multiclass-classification results}

\label{tab:res_multiclass}
\footnotesize\setlength{\tabcolsep}{2pt}
\begin{tabular}
{ll|cccccccc|cccccccc}
\toprule
\multicolumn{2}{c|}{Backbone} & \multicolumn{8}{c|}{TabICL v2} & \multicolumn{8}{c}{TabPFN v3}\\
\midrule
\rowcolor{ccthl}
\multicolumn{2}{c|}{Method}
& \multicolumn{2}{c}{Zero-Shot} & \multicolumn{2}{c}{Full FT} & \multicolumn{2}{c}{PEFT} & \multicolumn{2}{c|}{CoCoTab}
& \multicolumn{2}{c}{Zero-Shot} & \multicolumn{2}{c}{Full FT} & \multicolumn{2}{c}{PEFT} & \multicolumn{2}{c}{CoCoTab}\\
\midrule
Dataset & Metric & AUC & ACC & AUC & ACC & AUC & ACC & AUC & ACC & AUC & ACC & AUC & ACC & AUC & ACC & AUC & ACC\\
\midrule
\multirow{4}{*}{TALENT}
 & {<}1K & 0.9325 & 0.8206 & 0.9301 & 0.8095 & 0.7936 & 0.6671 & \textbf{\textcolor{cctauc}{0.9329}} & \textbf{\textcolor{cctauc}{0.8284}} & 0.9314 & 0.8299 & 0.9314 & 0.8294 & 0.9323 & 0.8286 & \textbf{\textcolor{cctauc}{0.9343}} & \textbf{\textcolor{cctauc}{0.8322}} \\
 & 1K--10K & 0.9286 & 0.8180 & 0.9183 & 0.7999 & 0.8775 & 0.7099 & \textbf{\textcolor{cctauc}{0.9298}} & \textbf{\textcolor{cctauc}{0.8181}} & 0.9262 & 0.8105 & 0.9263 & 0.8108 & 0.9296 & 0.8165 & \textbf{\textcolor{cctauc}{0.9312}} & \textbf{\textcolor{cctauc}{0.8228}} \\
 & 10K--100K & 0.9357 & 0.8075 & 0.9128 & 0.7718 & 0.8597 & 0.6962 & \textbf{\textcolor{cctauc}{0.9452}} & \textbf{\textcolor{cctauc}{0.8545}} & 0.9323 & 0.7964 & 0.9324 & 0.7969 & 0.9397 & 0.8280 & \textbf{\textcolor{cctauc}{0.9400}} & \textbf{\textcolor{cctauc}{0.8306}} \\
 & 100K--1000K & 0.9411 & 0.7537 & 0.8622 & 0.5544 & 0.8488 & 0.5470 & \textbf{\textcolor{cctauc}{0.9512}} & \textbf{\textcolor{cctauc}{0.8057}} & 0.9256 & 0.6941 & 0.9254 & 0.6948 & 0.9405 & 0.7497 & \textbf{\textcolor{cctauc}{0.9427}} & \textbf{\textcolor{cctauc}{0.7577}} \\
 & Overall & 0.9307 & 0.8131 & 0.9153 & 0.7833 & 0.8677 & 0.6967 & \textbf{\textcolor{cctauc}{0.9338}} & \textbf{\textcolor{cctauc}{0.8245}} & 0.9276 & 0.8034 & 0.9276 & 0.8037 & 0.9321 & 0.8159 & \textbf{\textcolor{cctauc}{0.9335}} & \textbf{\textcolor{cctauc}{0.8215}} \\
\midrule
\multirow{3}{*}{TabArena}
 & {<}1K & \textbf{\textcolor{cctauc}{1.0000}} & \textbf{\textcolor{cctauc}{0.9944}} & \textbf{\textcolor{cctauc}{1.0000}} & \textbf{\textcolor{cctauc}{0.9944}} & 0.9984 & 0.7111 & \textbf{\textcolor{cctauc}{1.0000}} & \textbf{\textcolor{cctauc}{0.9944}} & \textbf{\textcolor{cctauc}{1.0000}} & \textbf{\textcolor{cctauc}{1.0000}} & \textbf{\textcolor{cctauc}{1.0000}} & \textbf{\textcolor{cctauc}{1.0000}} & \textbf{\textcolor{cctauc}{1.0000}} & \textbf{\textcolor{cctauc}{1.0000}} & \textbf{\textcolor{cctauc}{1.0000}} & \textbf{\textcolor{cctauc}{1.0000}} \\
 & 1K--10K & 0.9459 & \textbf{\textcolor{cctauc}{0.8745}} & 0.8947 & 0.8073 & 0.8761 & 0.6886 & \textbf{\textcolor{cctauc}{0.9460}} & 0.8743 & 0.9395 & 0.8717 & 0.9393 & 0.8703 & 0.9375 & \textbf{\textcolor{cctauc}{0.8772}} & \textbf{\textcolor{cctauc}{0.9460}} & \textbf{\textcolor{cctauc}{0.8772}} \\
 & 10K--100K & 0.9953 & 0.9733 & 0.9945 & 0.9714 & 0.9723 & 0.4244 & \textbf{\textcolor{cctauc}{0.9970}} & \textbf{\textcolor{cctauc}{0.9778}} & 0.9948 & 0.9711 & 0.9947 & 0.9707 & 0.9955 & 0.9729 & \textbf{\textcolor{cctauc}{0.9956}} & \textbf{\textcolor{cctauc}{0.9732}} \\
 & Overall & 0.9607 & 0.9057 & 0.9240 & 0.8575 & 0.9073 & 0.6541 & \textbf{\textcolor{cctauc}{0.9610}} & \textbf{\textcolor{cctauc}{0.9062}} & 0.9560 & 0.9042 & 0.9559 & 0.9032 & 0.9547 & 0.9084 & \textbf{\textcolor{cctauc}{0.9608}} & \textbf{\textcolor{cctauc}{0.9085}} \\
\bottomrule
\end{tabular}

\end{table*}

\section{Experiments}
\subsection{Experimental Setup}
\noindent\textbf{Datasets.}
The evaluation covers two open-source tabular benchmark suites, i.e., TALENT \cite{talent} and TabArena \cite{tabarena}, together with three real-world datasets from Ant Group's insurance business, i.e., Long-term medical insurance, Short-term medical insurance, and Pet insurance. Table~\ref{tab:benchmark_statistics} reports summary statisticas for all datasets. Fig.~\ref{fig:open_stats} further presents the distributions of feature and sample counts across the TALENT and TabArena datasets, most of which are small or medium. The three insurance datasets are constructed from tables used by the Ant Insurance service in Alipay, with each dataset defining a binary classification task. Before use, the raw data undergo privacy-preserving anonymization. The resulting datasets exclude personally identifiable information, account and contact details, raw transaction identifiers, precise location data, and any other fields that could directly identify individual users.

\noindent\textbf{Training Details.}
All experiments are conducted on 16 Alibaba T-Head Zhenwu 810E PPUs, each equipped with 96 GB of memory. Model optimization uses AdamW with an initial learning rate of \(1\times10^{-5}\), a weight decay of \(0.01\), and a gradient-clipping threshold of \(1.0\). The learning rate follows a cosine schedule with linear warmup over the first \(10\%\) of the training steps. FP16 automatic mixed precision is enabled for all training runs. Each dataset is stratified into training, validation, and test sets at a ratio of \(7{:}2{:}1\). Training proceeds for at most 60 epochs and terminates early if validation performance fails to improve for 10 consecutive epochs.  All results are run 3 times with different random seeds.

\noindent\textbf{TFMs Backbones.}
Two SOTA TFMs, i.e., TabICL v2 \cite{tabiclv2} and TabPFN v3 \cite{tabpfnv3}, serve as the backbone models. Their official implementations and pretrained checkpoints are used throughout the experiments. Due to the licensing terms, TabPFN v3 is used only for non-commercial experiments on the open-source benchmarks. Each backbone retains its official preprocessing pipeline. For example, TabICL v2 mean-imputes NaNs without indicators, whereas TabPFN v3 preserves special-value information using an indicator encoding NaN, \(+\mathrm{Inf}\), and \(-\mathrm{Inf}\) as \(-2.0\), \(2.0\), and \(4.0\), respectively.

\noindent\textbf{Baselines.}
Four learning strategies are compared: zero-shot inference, full fine-tuning, LoRA-based parameter-efficient fine-tuning (PEFT) from TabTune \cite{tabtune}, and our CoCoTab. For a fair comparison, the context length, query length, number of estimators, and chunk size are held constant across all methods whenever applicable.

\noindent\textbf{Metrics.}
The evaluation metrics are accuracy and ROC-AUC. Accuracy measures the proportion of correctly classified samples, whereas ROC-AUC measures the ability to discriminate between positive and negative samples. Higher values indicate better performance.

\subsection{Main Results}
Table~\ref{tab:res_binary} and Table~\ref{tab:res_multiclass} report the results for binary and multiclass classification, respectively. Datasets are grouped into size bins by the numbers of samples (rows), and each entry reports the mean ROC-AUC or accuracy across the datasets in the corresponding bin. For each metric, the best value across all baselines is highlighted in \textcolor{cctauc}{\textbf{bold red}}. \texttt{--} indicates that the corresponding result is unavailable because of the restrictions imposed by TabPFN v3's non-commercial license. We highlight the following observations from these results: 
(1) Fine-tuning generally outperforms zero-shot inference with sufficient labeled data, whereas zero-shot inference remains competitive in low-resource settings. For example, on TabArena datasets with fewer than 1K samples using TabICL v2, zero-shot inference and CoCoTab perform comparably, likely because limited supervision hinders effective adaptation. These results suggest that zero-shot inference is preferable in cold-start or privacy-constrained settings, whereas fine-tuning becomes advantageous once sufficient labeled data are available. 
(2) CoCoTab achieves the best performance in 73 of 82 settings. This advantage may be because of its explicit modeling of pairwise and higher-order column correlations based on LLM-derived column knowledge, reducing the distribution gap between synthetic pre-training data and real-world tables. 
(3) On the larger and more imbalanced insurance datasets from Ant Group, ACC is dominated by class prevalence and threshold calibration; we therefore focus on AUC.
CoCoTab consistently achieves the best ROC-AUC, outperforming the second-best by average 0.30 percentage points. Unlike baselines that rely solely on sample-wise objectives and may therefore favor the majority class under severe imbalance, CoCoTab preserves pretrained tabular knowledge while incorporating semantic structural priors, enabling more reliable ranking of rare yet consequential outcomes. This capability is particularly valuable in insurance applications such as abnormal-claim detection and customer-churn prediction. 
(4) Table~\ref{tab:appx_tree_talent} compares representative tree-based and conventional neural baselines with the foundation-model strategies on TALENT-Binary. We report average accuracy. The results show that CoCoTab ranks first, beating every tree-based and neural baseline and matching its lead among the foundation-model strategies in Table~\ref{tab:res_binary}.

\begin{table}[ht]
\centering
\caption{Comparison with tree-based and conventional baselines on TALENT-Binary (avg.\ accuracy over 120 datasets).}

\label{tab:appx_tree_talent}
\footnotesize\setlength{\tabcolsep}{6pt}
\begin{tabular}{lc}
\toprule
\rowcolor{ccthl} Method & Avg ACC \\
\midrule
\multicolumn{2}{l}{\textit{Tree-based \& neural baselines}} \\
XGBoost~\cite{xgboost} & 0.8394 \\
LightGBM~\cite{lightgbm} & 0.8411 \\
CatBoost~\cite{catboost} & 0.8409 \\
Random Forest & 0.8294 \\
MLP & 0.8352 \\
RealMLP & 0.8477 \\
ExcelFormer & 0.8264 \\
\midrule
\multicolumn{2}{l}{\textit{Foundation models --- TabICL v2~\cite{tabiclv2}}} \\
Zero-Shot & 0.8586 \\
Full FT & 0.7942 \\
PEFT~\cite{tabtune} & 0.7184 \\
\textbf{CoCoTab (ours)} & \textbf{\textcolor{cctauc}{0.8633}} \\
\midrule
\multicolumn{2}{l}{\textit{Foundation models --- TabPFN v3~\cite{tabpfnv3}}} \\
Zero-Shot & 0.8580 \\
Full FT & 0.8578 \\
PEFT~\cite{tabtune} & 0.8587 \\
\textbf{CoCoTab (ours)} & \textbf{\textcolor{cctauc}{0.8627}} \\
\bottomrule
\end{tabular}

\end{table}

\subsection{Robustness to Context Selection}
Large-scale insurance datasets exceed the context capacity of TFMs, requiring row sampling to construct inference contexts. We evaluate CoCoTab with context lengths 2K, 5K, 10K rows under two sampling strategies: \textit{Random}, which samples rows uniformly at random, and \textit{Balanced}, which enforces a balanced class distribution. Table~\ref{tab:robustness} reports the ROC-AUC results on the Long-Term and Short-Term datasets using TabICL v2 as the backbone. As length increases, the performance of CoCoTab improves. CoCoTab outperforms baselines in almost all cases, demonstrating robustness to context selection. 
This superiority may be because of its global modeling of column correlations, which captures dataset-level correlations that are not tied to particular sampled context. Moreover, the balanced strategy is more effective on more severe imbalanced Short-Term datasets. 

\begin{table}[t]
\centering
\caption{AUC Results about context choice.}
\label{tab:robustness}

\footnotesize\setlength{\tabcolsep}{2pt}
\begin{tabular}{c|c|ccc|ccc}
\toprule
\multirow{2}{*}{Data.} & Strategy & \multicolumn{3}{c|}{Random} & \multicolumn{3}{c}{Balanced} \\ \cmidrule(l){2-8} 
\rowcolor{ccthl}
 & Method & Zero-Shot & Full FT & CoCoTab & Zero-Shot & Full FT & CoCoTab \\ 
\midrule
\multirow{3}{*}{\rotatebox{90}{Long.}} & 2K & 0.5477 & 0.5497 & \textbf{\textcolor{cctauc}{0.5520}} & 0.5456 & 0.5575 & \textbf{\textcolor{cctauc}{0.5599}} \\
 & 5K & 0.5597 & 0.5548 & \textbf{\textcolor{cctauc}{0.5610}} & 0.5528 & 0.5614 & \textbf{\textcolor{cctauc}{0.5704}} \\
 & 10K & 0.5686 & 0.5347 & \textbf{\textcolor{cctauc}{0.5711}} & 0.5758 & 0.5951 & \textbf{\textcolor{cctauc}{0.5967}} \\
\midrule
\multirow{3}{*}{\rotatebox{90}{Short.}} & 2K & 0.5128 & 0.5551 & \textbf{\textcolor{cctauc}{0.5670}}  & 0.5574 & 0.5614 & \textbf{\textcolor{cctauc}{0.5682}}\\
 & 5K & 0.5321 & 0.5436 & \textbf{\textcolor{cctauc}{0.5754}} & \textbf{\textcolor{cctauc}{0.5767}} & 0.5729 & 0.5761 \\
 & 10K & 0.5538 & 0.5736 & \textbf{\textcolor{cctauc}{0.5804}} & 0.5768 & 0.5994 & \textbf{\textcolor{cctauc}{0.6021}} \\
\bottomrule
\end{tabular}

\end{table}

\subsection{Ablation Study}

\begin{table}[t]
\footnotesize\setlength{\tabcolsep}{2pt}
\centering
\caption{AUC Results about ablations.}

\label{tab:ablation}
\begin{tabular}{c|cccccc|c}
\toprule
\rowcolor{ccthl} Dataset & w/o adp & w/o hyper & w/o conv & w/o loss & statistic & single &  CoCoTab\\
\midrule
TALENT-Bin & 0.8853 & 0.8851 & 0.8852 & 0.8854 & 0.8854 & 0.8850 & \textbf{\textcolor{cctauc}{0.8855}} \\
Long-Term & 0.5782 & 0.5680 & 0.5880 & 0.5779 & 0.5782 & 0.5780 & \textbf{\textcolor{cctauc}{0.5967}} \\
Pet & 0.5941 & 0.5960 & 0.6066 & 0.6032 & 0.6063 & 0.6127 & \textbf{\textcolor{cctauc}{0.6239}} \\
\bottomrule
\end{tabular}

\end{table}

To evaluate the proposed components of CoCoTab, we conduct ablation studies on TALENT-Bin (120 datasets), TALENT-Multi (8 datasets), and Long-Term based on TabICL v2. For the adaptive graph module, \textit{w/o adp} removes the adaptive graph; \textit{w/o hyper} removes the hypergraph; \textit{w/o conv} removes the hypergraph convolution; \textit{w/o loss} removes the hypergraph loss; \textit{statistic} constructs the hypergraph using Pearson correlations, and \textit{single} uses a single LLM query without consensus. 
Table~\ref{tab:ablation} reports the results, demonstrating that:
(1) Removing the adaptive graph, LLM-driven hypergraph, hypergraph convolution, and structural loss leads to performance degradation, validating the effectiveness of the proposed components. 
(2) \textit{statistic} underperforms \textit{single}, demonstrating the benefit of LLM-derived semantic knowledge over purely statistical correlations. CoCoTab further outperforms \textit{single}, indicating that multi-run consensus reduces sensitivity to unstable individual LLM outputs.

\begin{figure}[t]
    \centering
    \includegraphics[width=\linewidth]{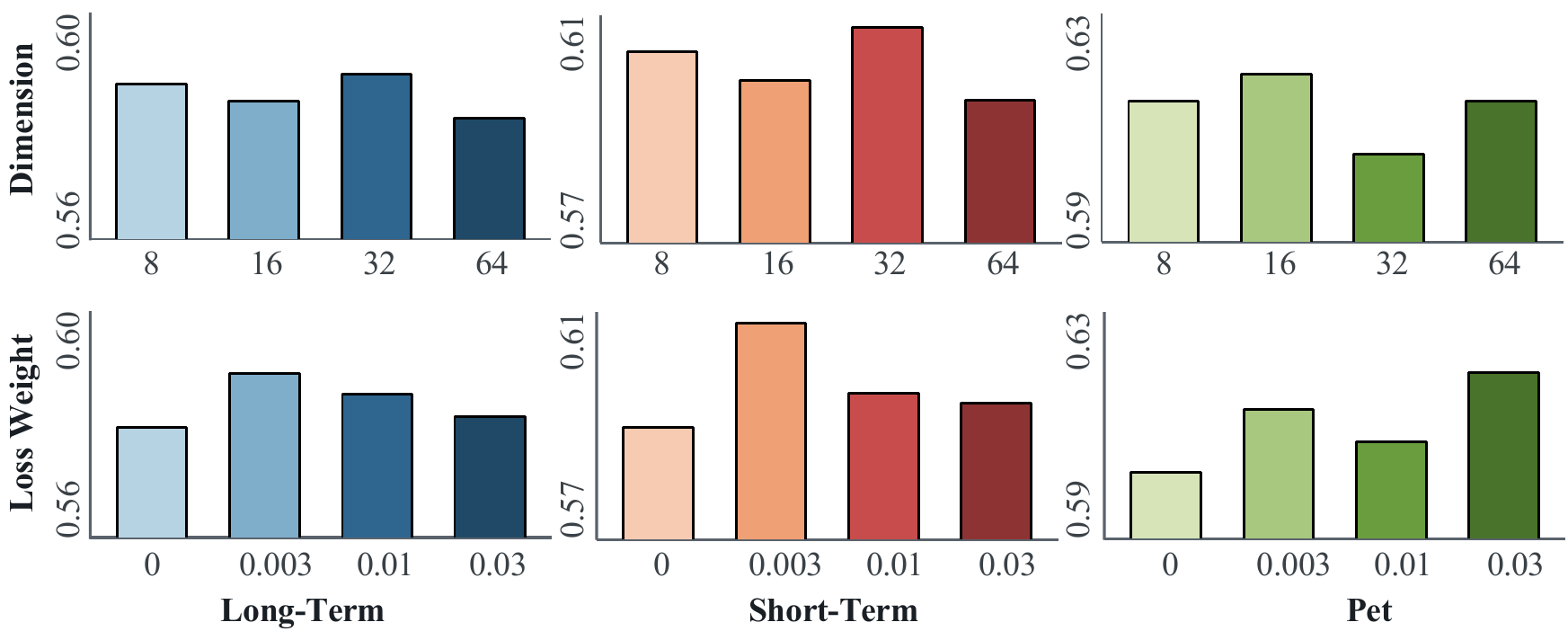}
    \caption{AUC Results about the sensitivity of the adaptive-graph embedding dimension and hypergraph-loss weight.}
    \label{fig:hyperparameter_sensitivity}
    
\end{figure}

\subsection{Hyperparameter Sensitivity}
To evaluate the hyperparameter sensitivity, we focus on two key hyperparameters: the adaptive graph embedding dimension \(d_{\mathrm{m}}\), which controls the capacity for pairwise correlation modeling, and the hypergraph-loss weight \(\lambda\), which controls the strength of higher-order regularization. All other hyperparameters are fixed. 
As shown in Fig.~\ref{fig:hyperparameter_sensitivity}, \(d_{\mathrm{m}}\) is varied over \(\{8,16,32,64\}\). The higher-dimensional Long-Term and Short-Term datasets (both more than 600 columns) benefit from \(d_{\mathrm{m}}=32\), whereas a smaller dimension of 16 suffices for Pet (approximately 400 columns). This suggests that datasets with more columns may require greater embedding capacity, while an excessively large dimension provides no consistent gain. 
The loss weight \(\lambda\) is varied over \(\{0,0.003,0.01,0.03\}\). Overall, a small nonzero weight effectively incorporates higher-order semantic structure without overly constraining the prediction objective. Pet exhibits an improvement at \(\lambda=0.03\), suggesting that its predictive structure may depend more strongly on higher-order column correlations.

\begin{table}
\centering
\caption{Efficiency Comparison on the Long-Term dataset.}

\label{tab:efficiency}
\resizebox{\linewidth}{!}{
\begin{tabular}{cccccc}
\toprule
\rowcolor{ccthl}
Method & Training (s) & Inference (s) & \# Params & GPU (GB) & AUC \\
\midrule
Zero-Shot & 0 & 22.4 & 0 & 83.6 & 0.5758 \\
Full FT & 285 & 21.7 & 27,552,258 & 83.7 & 0.5951 \\
PEFT & 379 & 26.8 & 10,573,280 & 91.5 & 0.5397 \\
\midrule
CoCoTab & 111 & 28.0 & 62,074 & 73.3 & 0.5967 \\
\bottomrule
\end{tabular}}

\end{table}

\subsection{Efficiency Analysis}
We conduct the efficiency experiments on the Long-Term, i.e., the largest medical insurance dataset, containing 3.37M samples and 632 features. CoCoTab is compared with full fine-tuning and PEFT in terms of training time, inference time, trainable parameters, peak GPU memory usage, and AUC, using TabICL v2 as the backbone.

As shown in Table~\ref{tab:efficiency}, CoCoTab avoids the computational cost of full fine-tuning by updating only a lightweight subset of parameters. Its trainable-parameter count remains comparable to zero-shot, with only the column embeddings introduced by the proposed modules as additional parameters. Moreover, FlexAttention \cite{flexattention} used in CoCoTab reduces the per-epoch training time from 379\,s to 111\,s, yielding a \(3.4\times\) speedup over PEFT. Overall, CoCoTab achieves a favorable efficiency-performance trade-off, improving predictive performance while retaining a lightweight parameter budget.

\section{Conclusion and Future Work}
We introduce \textbf{CoCoTab}, a fine-tuning framework that adapts pretrained TFMs through pairwise adaptive graphs and LLM-derived consensus hypergraphs. Across public benchmarks and real-world insurance datasets from Ant Group, CoCoTab consistently outperforms zero-shot inference, full fine-tuning, and LoRA with a small trainable-parameter budget. These results highlight the practical value of explicit column-structure priors.

A key limitation of CoCoTab is that its graph components encode static priors and thus cannot capture instance-specific or temporally evolving correlations. Future work will develop dynamic graphs and hypergraphs that are conditioned on individual samples and updated over time. We will further evaluate these dynamic structures on insurance-specific tasks, including claim frequency and severity estimation, as well as time-to-claim and policy-lapse modeling, where correlations among policyholder attributes, coverage information, and behavioral signals may evolve throughout the policy lifecycle.

\section*{Ethics and Privacy Statement}
All experiments involving real-world insurance data were conducted under applicable data-governance, privacy, and security requirements, using de-identified data and controlled access to reduce the risks of unauthorized disclosure or re-identification. CoCoTab improves claims-risk prediction and ranking, and may help insurers assess underwriting risk more efficiently, but its publication or deployment could also facilitate intrusive profiling, reproduce historical biases, or unfairly affect access to insurance when model scores inform underwriting decisions. These potential benefits should be balanced against privacy, fairness, and safety risks through purpose limitation, subgroup fairness audits, temporal monitoring, and meaningful human review rather than fully automated consequential decisions.

\section*{GenAI Disclosure}
Generative AI tools, specifically Qwen 3.6 and ChatGPT 5.6, were used to improve the clarity, grammar, and presentation of the manuscript. Qwen 3.6 was also used to construct the LLM-driven consensus hypergraph. All AI-generated outputs were reviewed and verified by the authors. The research ideas, methods, analyses, and conclusions were developed by the authors, who take full responsibility for the content of the final manuscript.

\bibliographystyle{ACM-Reference-Format}
\bibliography{reference}

\end{document}